\documentclass[letterpaper, 10 pt, conference]{ieeeconf}  

\IEEEoverridecommandlockouts                              %
\usepackage{caption, cuted}
\usepackage{lipsum}
\usepackage{makecell}
\usepackage{graphicx}
\usepackage{algorithm}
\usepackage{algpseudocode}
\usepackage{flushend}
\usepackage{booktabs}
\usepackage{svg}
\usepackage{siunitx}
\usepackage[accsupp]{axessibility}

\usepackage{amsmath}
\usepackage{amssymb}
\usepackage{makecell}
\usepackage{multirow}
\usepackage{subcaption}

\usepackage{hyperref}
\hypersetup{colorlinks,allcolors=black}
\usepackage{xcolor}
\usepackage{soul}
\usepackage[capitalize]{cleveref}
\crefname{section}{Sec.}{Secs.}
\Crefname{section}{Section}{Sections}
\Crefname{table}{Table}{Tables}
\crefname{table}{Tab.}{Tabs.}

\begin{document}

\title{Detect Then Refine: Image-Derived Geometry for LiDAR Map Updating}


\author{
    Chad Lin$^{1}$\qquad
    Tat-Jun Chin$^{1}$\qquad
    Sourav Garg$^{2}$\qquad
    Feras Dayoub$^{1}$\\
    Australian Institute for Machine Learning (AIML), Adelaide University, Australia$^{1}$\\
    Robotics Research Center, IIIT-Hyderabad, India$^{2}$\\
    {\tt\small
    \{chad.lin, tat-jun.chin, feras.dayoub\}@adelaide.edu.au}\\
    {\tt\small sourav.garg@iiit.ac.in}
}


\maketitle

\begin{abstract}

City-scale LiDAR point-cloud maps are widely deployed in autonomous driving and urban planning, yet they decay as the world changes. Buildings are constructed, demolished, or remodeled. Keeping them current by re-surveying with LiDAR is accurate but costly, and thus updates occur only at low frequency. Cameras offer a complementary, high-frequency signal: 2D images are cheap and ubiquitous, and feed-forward image-to-3D predictors have advanced rapidly, making image-derived geometry an increasingly viable proxy for LiDAR, though still a noisier one. We frame camera-driven map maintenance as coupled change detection and change-object refinement, which raises an ordering question: refine image-derived points to LiDAR-grade quality and then detect change, or detect change first and refine the changed region only? We first characterize the gap between image-derived and LiDAR geometry, separating absolute pose error from relative shape error, and show that refinement is needed for existing image-derived geometry methods. We then compare optimization-based and learned refinement of the change-object points isolated by 3D change detection. We present the first systematic evaluation of image-derived geometry for LiDAR map updating, benchmarking on the SceneEditedV2 dataset, where our refinement reduces both $P_{95}$ absolute error and relative shape error on VGGT-derived geometry from 1.521\,m to 1.231\,m and from 0.530\,m to 0.313\,m, respectively. Our source code is available at: https://github.com/ChadLin9596/SceneUpdate-Detect-Then-Refine.

\end{abstract}

\begin{figure}[t]
    \centering
    \includegraphics[width=0.47\textwidth]{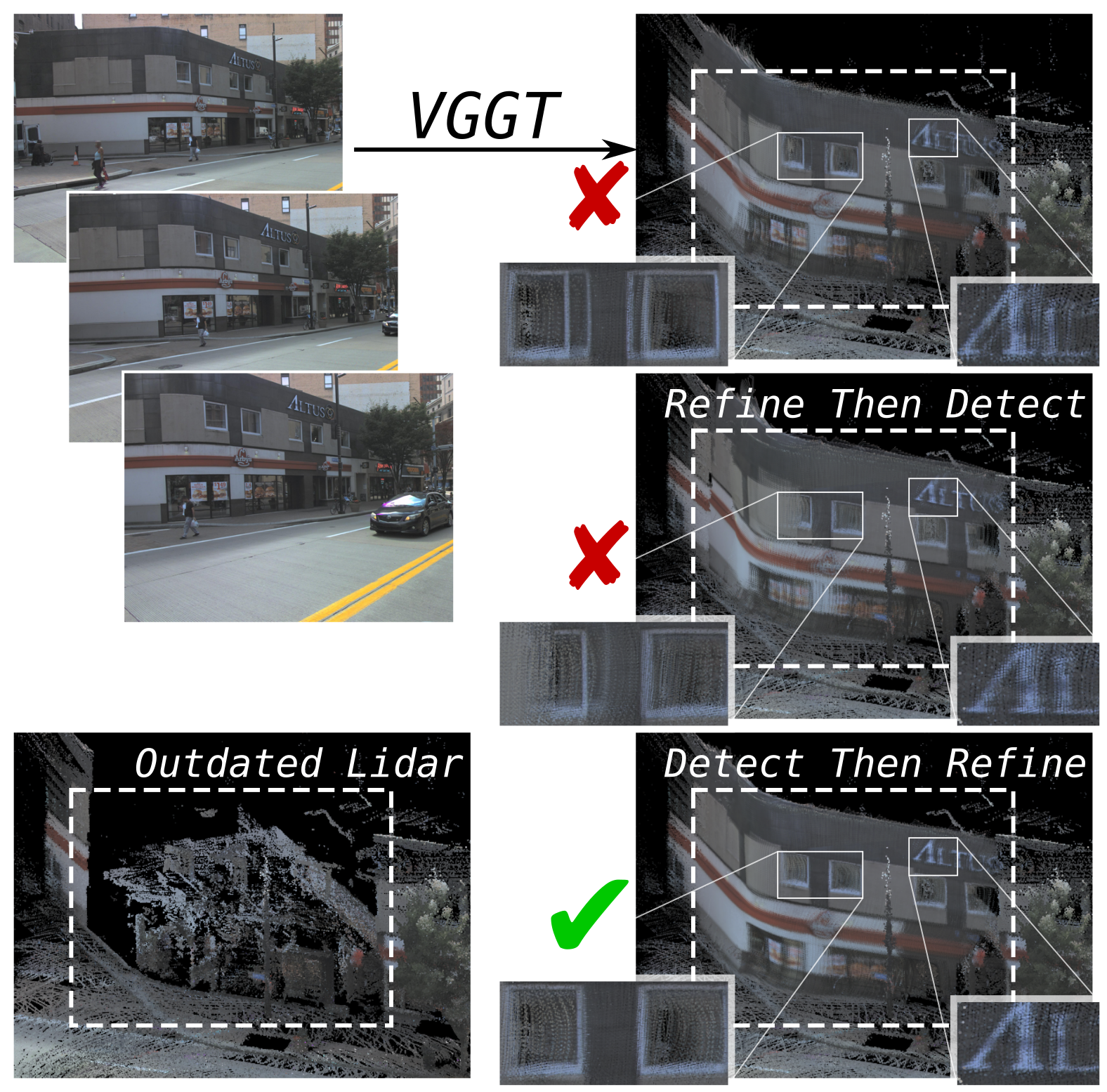}
    \caption{\textbf{Why detect before refinement?} The outdated LiDAR map (bottom left) does not contain the corresponding building surface which can be seen by images (top left). Refining the complete image reconstruction (top right) therefore creates invalid correspondences with obsolete geometry (middle right). We first localize the change and then refine only its image-derived points using persistent LiDAR surroundings as an indirect metric reference (bottom right).}
    \label{fig:hook-figure}
\end{figure}

\section{Introduction}
\label{sec:intro}

High-definition (HD) point-cloud maps provide geometric priors for localization, perception, and motion planning, but their value depends on agreement with the physical environment. As urban scenes change, outdated geometry can undermine map-based autonomy \cite{jo2018simultaneous,pannen2020keep}. Repeated surveys with mapping-grade LiDAR provide accurate updates but are costly to perform frequently at city scale. Cameras offer a complementary source of current observations, and recent image-to-3D methods have substantially improved the geometry recoverable from RGB images \cite{colmap1,colmap2,vggt,mapany,depanyv3}. This raises a practical question: can image-derived geometry be made sufficiently accurate for updating an existing LiDAR map?

Map updating imposes stricter requirements than conventional visual reconstruction. Image-derived geometry must be correctly positioned in the global map frame while remaining geometrically consistent across views. Refinement is particularly difficult for changed regions because their current surfaces may be absent from the outdated map, violating the surface-overlap assumption underlying standard point-cloud registration. We focus on additive building-surface changes and use persistent surroundings, including the ground and neighboring structures, as an indirect metric reference for geometry that has no current LiDAR observation.

This asymmetry creates an ordering question. Refining the complete image reconstruction before detecting changes exposes the process to invalid correspondences between new surfaces and the outdated map. Alternatively, detecting the changed region first allows refinement to operate on its image-derived geometry using only persistent map context. We therefore investigate whether refinement should precede change detection or whether a detect-then-refine strategy produces more reliable map updates.

A recent work introduced SceneEdited, a city-scale benchmark for updating LiDAR point-cloud maps from current RGB observations \cite{sceneedtied}. SceneEdited defined the image-guided point-cloud map-updating task, provided controlled outdated-map variants and multimodal change annotations, and evaluated initial image-to-3D baselines. The results exposed a gap between detecting where a map has changed and recovering geometry accurate enough to insert into it. The present work addresses that next stage. We extend SceneEdited with a building-focused collection, denoted SceneEditedV2, and investigate how reconstruction errors propagate through a change-aware map-updating pipeline.

Our contributions are as follows:

\begin{itemize}
    \item We introduce SceneEditedV2, a building-surface-focused extension containing 104 scenes, with refinement supervision and geographically disjoint training, validation, and test partitions.
    
    \item We introduce an evaluation protocol that separates absolute map-frame error from cross-frame relative consistency error, and use it to characterize COLMAP, Depth Anything 3, VGGT, and MapAnything at two sampling resolutions.
    
    \item We propose scene-specific online flow matching for refining image-derived change geometry using persistent LiDAR context, without requiring current LiDAR observations of the changed surface.
    
    \item We demonstrate that change localization is important for effective refinement: whole-scene refinement generally degrades geometry, whereas detect-then-refine enables substantial reductions in map-frame and cross-frame consistency errors.
\end{itemize}

\section{Related Works}
\label{sec: relwork}

\paragraph{Long-term map maintenance and image-guided updating}
Maintaining a geometrically consistent representation of a changing environment is a longstanding problem in robotics. Early work on long-term 3D map maintenance investigated how repeated observations can be integrated while suppressing transient or dynamic geometry \cite{pomerleau2014longterm}. Subsequent systems have updated high-definition (HD) maps from crowdsourced vehicle LiDAR \cite{kim2021updating} or from semantic landmarks extracted from geo-referenced dashboard-camera videos \cite{zhanabatyrova2023automatic}. Most directly related to the work, SceneEdited introduced a city-scale benchmark for updating LiDAR maps from current RGB observations, including controlled map edits, multimodal change annotations, and initial image-to-3D reconstruction baselines \cite{sceneedtied}. The present work builds on SceneEdited but addresses the subsequent geometric problem: determining whether image-derived change geometry is sufficiently accurate for insertion into a metric map and refining its global placement and local shape using the unchanged LiDAR surroundings.

\paragraph{Change detection in evolving 3D environments}
Map change detection has been studied using both image-to-map comparison and multi-temporal 3D observations. Yew and Lee reconstruct point clouds from vehicle images collected at different times, apply learned non-rigid registration, and subsequently detect structural differences \cite{yew2021cityscale}; this represents a refine-then-detect ordering, whereas we explicitly examine whether change localization should precede geometric refinement. Diff-Net detects map changes by comparing features from current camera images with rendered HD-map observations \cite{he2022diffnet}. For point-cloud inputs, ME-CPT introduces a cross-temporal transformer for learning change features from multi-temporal airborne LiDAR \cite{zhang2025mecpt}.

Related work on persistent scene representations, including Living Scenes \cite{zhu2024living} and GaME \cite{yugay2026game}, relocalizes objects or updates scene models as environments evolve. These approaches primarily detect change, associate repeated observations, or update reconstructed scene representations. In contrast, we study the recovery of metrically consistent geometry for a changed object whose current surface is observed only in RGB images and has no valid counterpart in the outdated LiDAR map.

\paragraph{Image-derived geometry and cross-source refinement} Classical structure-from-motion and multi-view stereo pipelines such as COLMAP recover camera poses and dense geometry through feature correspondence, geometric optimization, and multi-view fusion \cite{colmap1,colmap2}. More recent feed-forward models directly predict depth, point maps, camera parameters, or correspondences from one or more images. DUSt3R \cite{wang2024dust3r} and MASt3R \cite{leroy2024mast3r} formulate reconstruction and matching in a common 3D representation, while VGGT jointly predicts cameras, depth, point maps, and tracks \cite{vggt}. MapAnything extends feed-forward reconstruction to metrically grounded and heterogeneous geometric inputs \cite{mapany}, and Depth Anything 3 targets reconstruction from arbitrary collections of views \cite{depanyv3}. The original SceneEdited study evaluated DUSt3R, MASt3R, and VGGT as sources of geometry for map updating \cite{sceneedtied}. Once reconstructed, such geometry can be aligned using iterative closest point \cite{besl1992icp, icp}, closed-form similarity alignment \cite{umeyama1991least}, robust correspondence-based estimators such as TEASER++ \cite{yang2021teaser}, or learned cross-source registration methods \cite{wang2025lprnet}. Recent approaches including Rectified Point Flow \cite{sun2025rpf} and Register Any Point \cite{pan2026rap} instead formulate point-cloud registration as conditional point generation using flow matching. 

Prior work has investigated camera-based map-change detection, LiDAR-based PCM updating, cross-source point-cloud registration, and the continual adaptation of neural scene representations. However, existing methods generally either stop at change localization, require a current range observation of the changed surface, or assume source--target surface overlap during registration. We instead study whether image-derived geometry for a changed object can be refined using only the unchanged LiDAR context that surrounds it, and whether this refinement should occur before or after change localization.
\section{Methodology}
\label{sec: method}

\subsection{Problem Formulation}

SceneEdited~\cite{sceneedtied} proposes the map update problem formulation: 
\begin{equation}
\begin{aligned}
    P_{\text{upd}} &= \texttt{MapUpdate}\ \!\bigl(P_{\text{out}}, \mathcal{I}_{\text{curr}}\bigr), \\[4pt]
    \text{with} \qquad P_{\text{upd}} &\approx P^*_{\text{upd}} .
\end{aligned}
\end{equation}
Here, $P_{\text{out}}$ is the outdated 3-D LiDAR point cloud, $\mathcal{I}_{\text{curr}}$ is a set of geo-referenced RGB images observing the current scene, and $P^*_{\text{upd}}$ is the ground-truth point cloud. We further reduce \texttt{MapUpdate} into \texttt{Refinement} and \texttt{Update}, separating the quality of refinement from the question of what is inserted into $P_{\text{out}}$.
\begin{equation}
\begin{aligned}
    \hat{\mathcal{I}}_{\text{curr}} &= \texttt{Refinement}\ \!\bigl(P_{\text{out}}, \mathcal{I}_{\text{curr}}\bigr), \\[4pt]
    P_{\text{upd}} &= \texttt{Update}\ \!\bigl( P_{\text{out}}, \mathcal{I}_{\text{curr}}, \hat{\mathcal{I}}_{\text{curr}} \bigr).
\end{aligned}
\end{equation}

\subsection{Change Detection and Refinement}

Compared to the standard registration problem, \texttt{Refinement} takes asymmetric inputs, which makes incorrect association likely. We introduce change detection into the refinement process, which raises an ordering question: whether \texttt{Refine then Detect} or \texttt{Detect then Refine}.
\begin{equation}
\begin{aligned}
    \texttt{Refine then Detect} &:\\
        P_{\text{curr}}^{\mathcal{I}} &= \texttt{ImgTo3DPredictor}\ \!\bigl( \mathcal{I}_{\text{curr}} \bigr)\\
        \hat{P}_{\text{curr}}^{\mathcal{I}} &= \texttt{Refinement}\ \!\bigl( P_{\text{out}}, P_{\text{curr}}^{\mathcal{I}} \bigr) \\
        C_{\text{curr}} &= \texttt{ChangeDetect}\ \!\bigl(P_{\text{out}}, \hat{P}_{\text{curr}}^{\mathcal{I}} \bigr)\\
        \hat{P}_{\text{curr}}^{\mathcal{I}, C} &\leftarrow \hat{P}_{\text{curr}}^{\mathcal{I}}, C_{\text{curr}} \\
    \texttt{Detect then Refine} &:\\
        P_{\text{curr}}^{\mathcal{I}} &= \texttt{ImgTo3DPredictor}\ \!\bigl( \mathcal{I}_{\text{curr}} \bigr)\\
        C_{\text{curr}} &= \texttt{ChangeDetect}\ \!\bigl(P_{\text{out}}, P_{\text{curr}}^{\mathcal{I}}\bigr) \\
        \hat{P}_{\text{upd}} &= P_{\text{out}} + \texttt{COLMAP}\ \!\bigl(\mathcal{I}_{\text{curr}}, C_{\text{curr}}\bigr)\\
        \hat{P}_{\text{curr}}^{\mathcal{I}} &= \texttt{Refinement}\ \!\bigl( \hat{P}_{\text{upd}}, P_{\text{curr}}^{\mathcal{I}} \bigr)\\
        \hat{P}_{\text{curr}}^{\mathcal{I}, C} &\leftarrow \hat{P}_{\text{curr}}^{\mathcal{I}}, C_{\text{curr}} \\
\label{eq:form}
\end{aligned}
\end{equation}
Here $\hat{P}_{\text{curr}}^{\mathcal{I}, C}$ is the changed object seen in the images but missing from $P_{\text{out}}$. 

\subsection{Context-Guided Refinement}


\subsubsection{Iterative-Closest Point (ICP)}

ICP~\cite{besl1992icp, icp} is a well-studied method for point cloud registration. It iteratively finds nearest neighbor point pairs between source and target point clouds, estimates a rotation matrix by singular value decomposition (SVD) and computes a translation vector to minimize distances between rotated image-derived and LiDAR point clouds. We utilize ICP to find one rotation matrix and one translation vector per image frame by minimizing the distance between image-derived and LiDAR points within the field of view (FOV) of the corresponding frame. We terminate when the process reaches 20 iterations, when the mean distance between nearest points fall below than $10^{-6}$\,m or when the change in mean distance across iterations falls below $10^{-6}$\,m. We constrain the rotation to yaw only and the translation to $x$ and $y$. 

\subsubsection{Graph-Optimization}

Inspired by Pose Graph Optimization (PGO)~\cite{pgo} and Pseudo-LiDAR++~\cite{you2019pseudo}, we implement a graph-based optimization that treats each image-derived point as a vertex in the graph. Each vertex finds the displacement that minimizes average distance error from linked edges. We build cross LiDAR-image edges and inner-image edges to minimize distances between LiDAR and image-derived points while maintaining the image-derived relative geometry.
\begin{itemize}
    \item minimize distances between LiDAR and image points on the same pixels, where initial distance must be less than $d_{img}^{lid}$ and both points belong to unchanged objects.
    \item retain original distance between an image point and its $K$ neighboring pixels, where the original distance must be less than $d_{img}^{img}$
\end{itemize}

We set $d_{img}^{lid}$ to $3$\,m, $K$ to $13$, and $d_{img}^{img}$ to $10$\,m. In addition, we  constrain the movable directions of each vertex along each pixel ray direction. For memory efficiency, we optimize this graph by Adam optimizer~\cite{adam} with 301 steps and 0.03 learning rate instead of building an $n\times m$ Jacobian matrix over edges and points.

\subsubsection{Online Flow Matching}

\begin{figure}[h]
    \centering
    \includegraphics[width=0.5\textwidth]{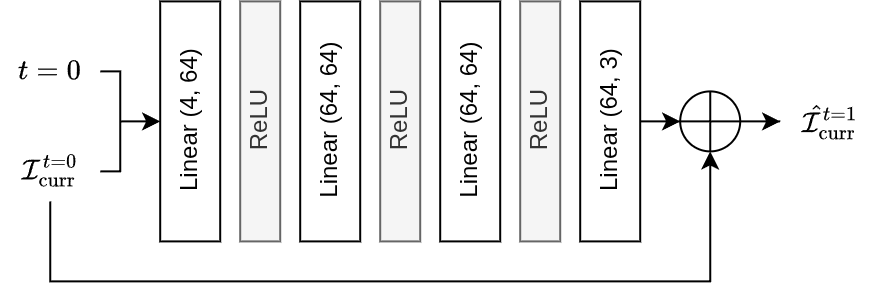}
    \caption{Model Architecture}
    \label{fig:flowmatch}
\end{figure}

We also cast refinement as a generation problem. We train a flow matcher~\cite{lipman2022flow, lipman2024flow} model to build a flow field between image-derived points and targeted LiDAR point clouds. We assume each scene will have different velocity fields, so we retrain the flow matching model for every scene. \cref{fig:flowmatch} shows the corresponding architecture. In the training stage, we scale both image and LiDAR points within the FOV of their corresponding image frames and randomly sample $10,000$ point pairs and $t$ between $0$ and $1$ for 300 iterations. During inference, we take the velocity at $t=0.5$ and estimate a one-step displacement for each image-derived point (midpoint sampling). We further form a grid Laplacian on each image to smooth the displacement magnitude of local patches.

\subsection{Map Update}

The goal is to insert buildings visible in the images but absent from the outdated LiDAR point cloud. We directly apply change detection on the refined image-derived point clouds and insert them into the outdated LiDAR point clouds, forming $ P_{\text{upd}}$.

\setlength{\tabcolsep}{2pt}

\begin{table}[!t]

    \centering
    \caption{\textbf{Metric Comparison of image-derived geometry:} CD, MHD and MPD use unfixed point pair (nearest neighbor) to compute error, where $\text{P}_{N}$ is the maximum distance over the best N percent fixed point pair (pixel-level association and occlusion filtering).}
    \resizebox{0.49\textwidth}{!}{
        \begin{tabular}{l | c c c | c c c | c c c}
            
            \toprule
            
            \multicolumn{1}{l|}{} &
            \multicolumn{3}{c|}{} & 
            \multicolumn{3}{c|}{Abs. Err.} &
            \multicolumn{3}{c}{Rel. Err.} \\
            
            Method &
            CD$\downarrow$ & MHD$\downarrow$ & MPD$\downarrow$ &
            $\text{P}_{50}\downarrow$ & $\text{P}_{85}\downarrow$ & $\text{P}_{95}\downarrow$ &
            $\text{P}_{50}\downarrow$ & $\text{P}_{85}\downarrow$ & $\text{P}_{95}\downarrow$ \\

            \midrule
            DepAny &
            5.472 & 1.301 & 0.732 &
            1.066 & 4.613 & 9.364 &
            1.053 & 2.940 & 4.036 \\
            
            COLMAP &
            \textbf{1.004} & \textbf{0.293} & \textbf{0.135} &
            \textbf{0.271} &          2.217 &          7.703 &
            \textbf{0.036} & \textbf{0.110} &          0.376 \\
            
            VGGT &
            1.182 &          0.445 &          0.262 &
            0.662 & \textbf{2.055} & \textbf{5.290} &
            0.051 &          0.237 &          0.696 \\
            
            MapAny &
            2.152 & 0.690 &          0.481 &
            1.023 & 2.913 &          6.427 &
            0.087 & 0.209 & \textbf{0.332} \\
            
            \bottomrule
        \end{tabular}
    }
    
    \label{tab:img_rec_qual}
\end{table}
\def\gridwidth{0.49\textwidth}
\def\gridwidthimg{0.19\textwidth}
\setlength{\tabcolsep}{2pt}

\begin{figure*}[t]
  \centering
  \begin{tabular}{c c}

    Abs. Err. (10\% Res.) & Rel. Err. (10\% Res.) \\
    \includegraphics[width=\gridwidth]{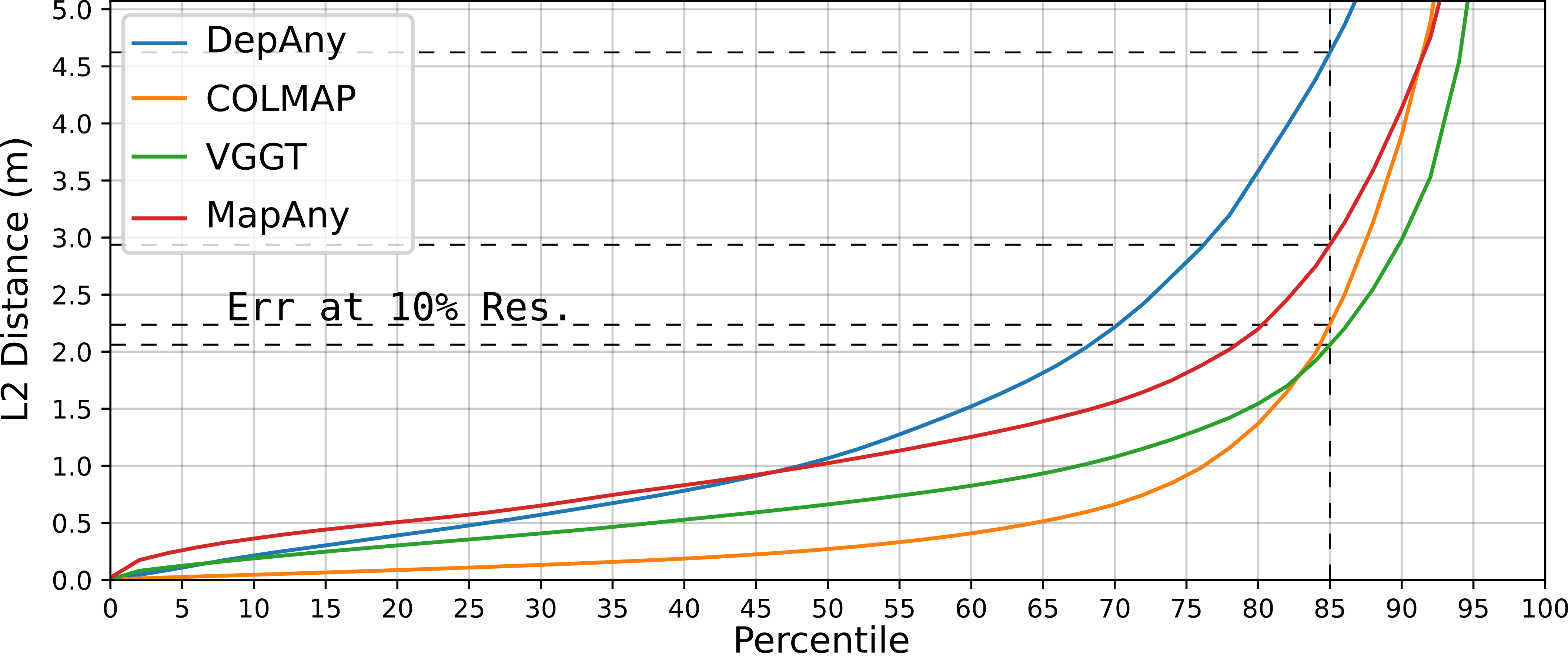} &
    \includegraphics[width=\gridwidth]{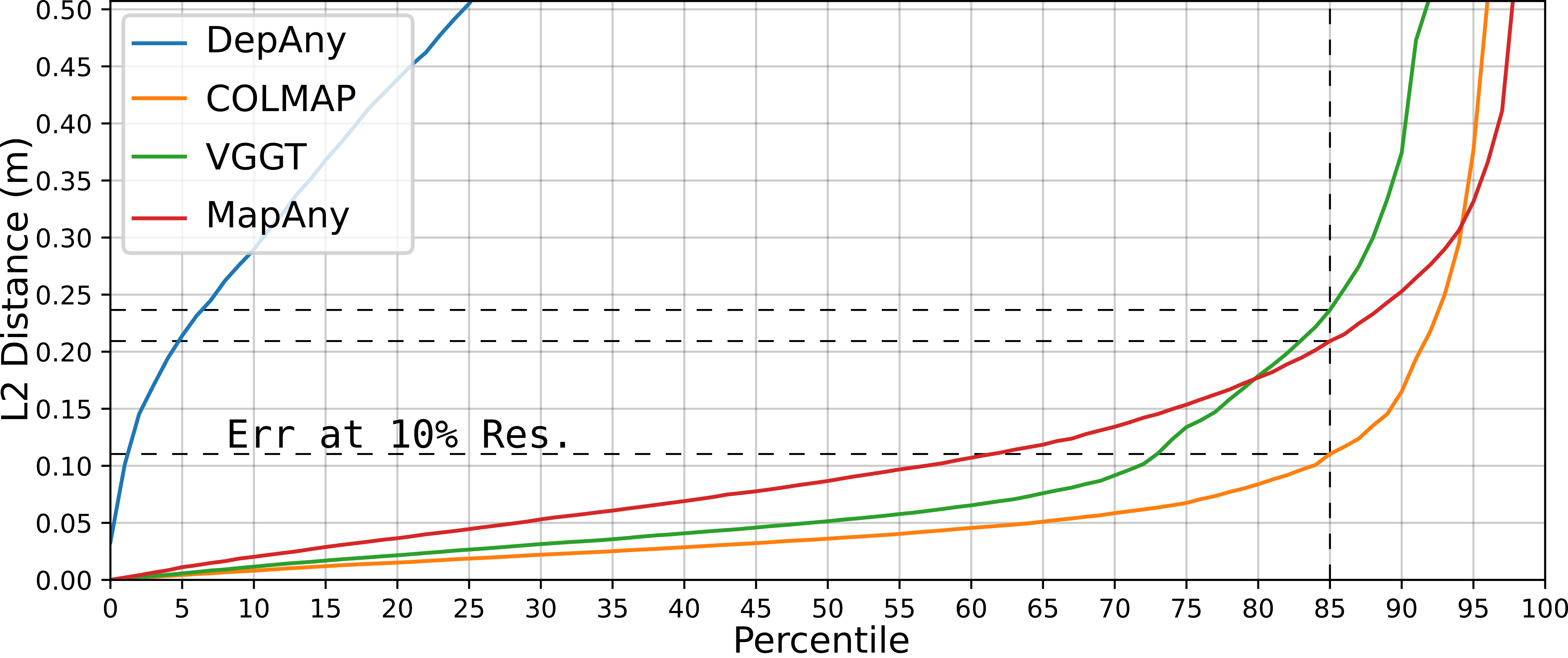} \\
    
    Abs. Err. (100\% Res.) & Rel. Err. (100\% Res.) \\
    \includegraphics[width=\gridwidth]{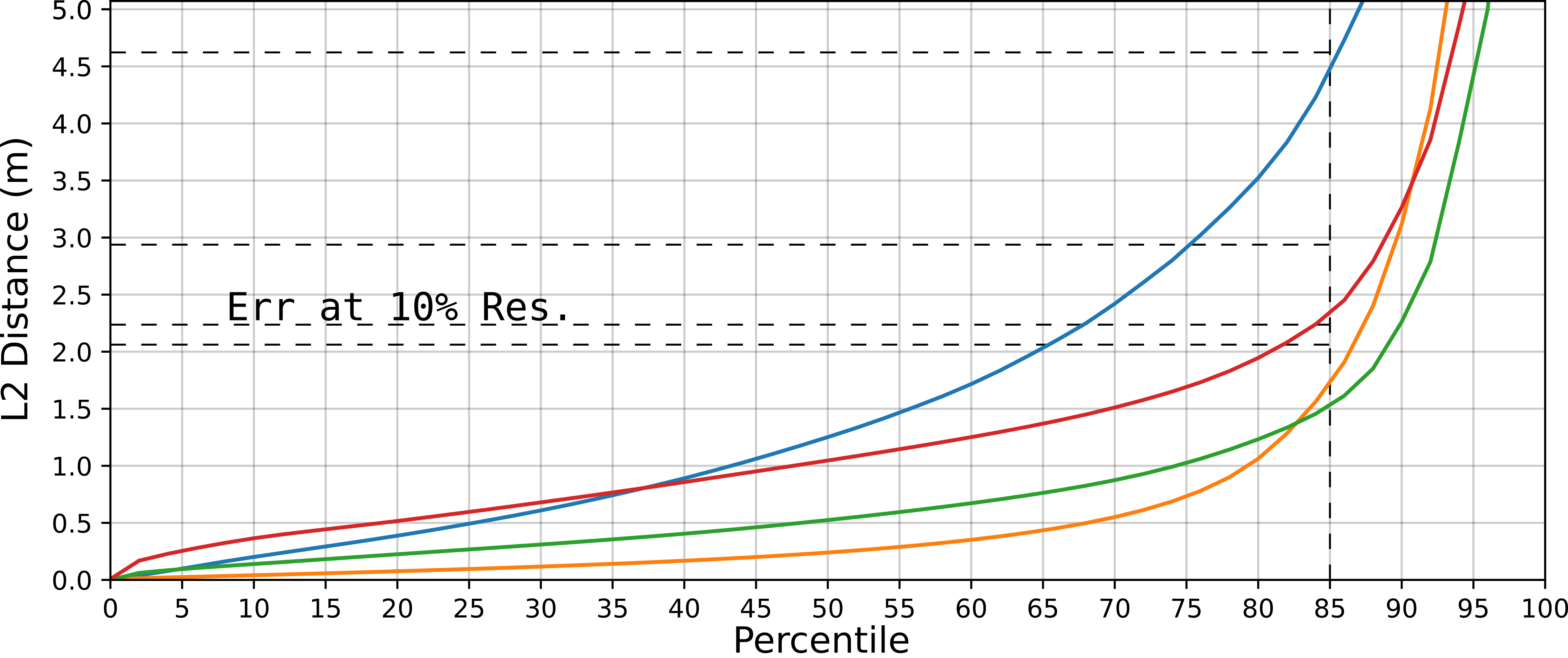} &
    \includegraphics[width=\gridwidth]{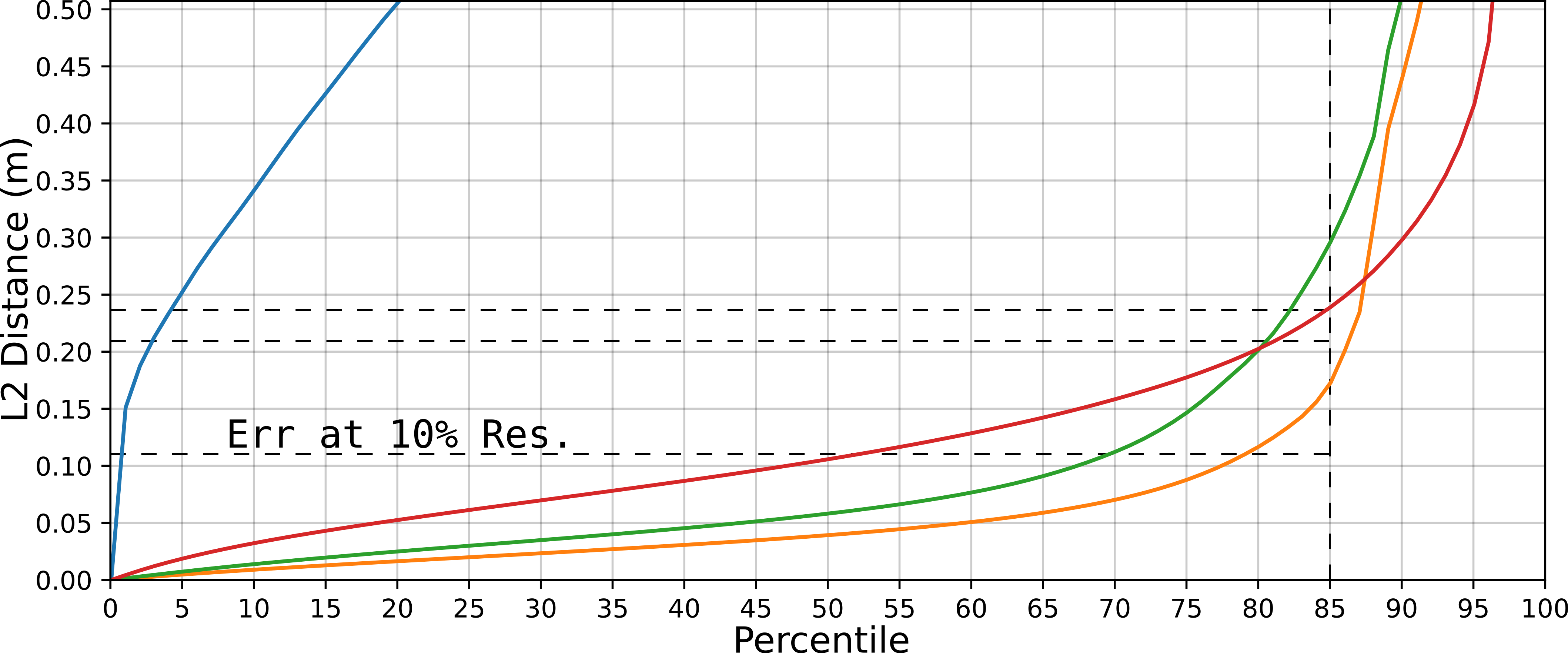} \\
    
  \end{tabular}

  \begin{tabular}{c c c c c}

     Lidar & DepAny\cite{depanyv3} & COLMAP\cite{colmap1, colmap2} & VGGT\cite{vggt} & MapAny\cite{mapany} \\

     \includegraphics[width=\gridwidthimg]{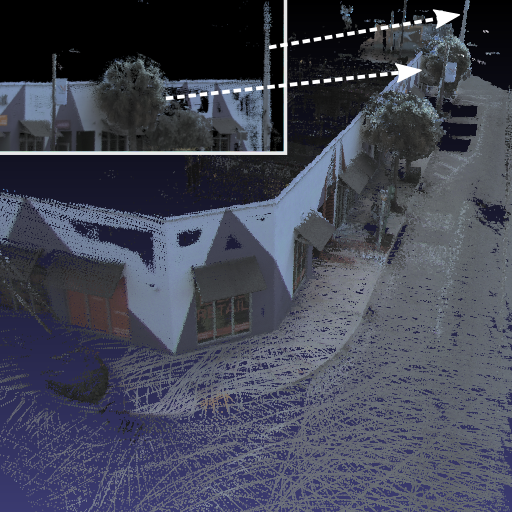} &
     \includegraphics[width=\gridwidthimg]{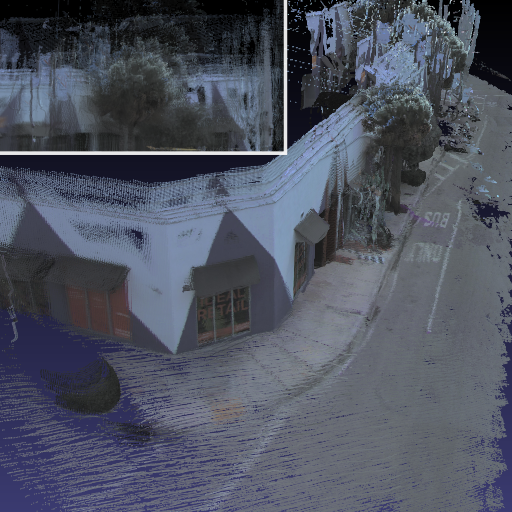} &
     \includegraphics[width=\gridwidthimg]{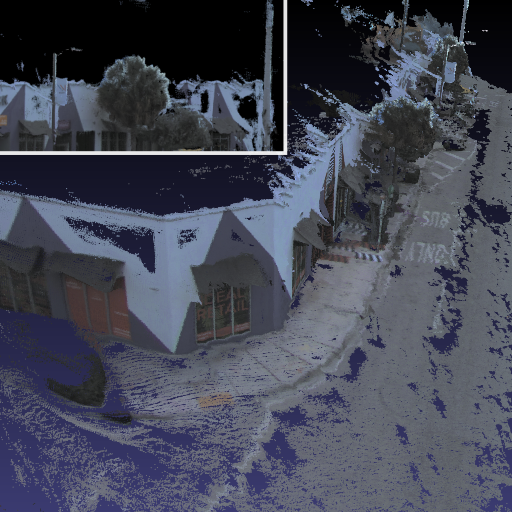} &
     \includegraphics[width=\gridwidthimg]{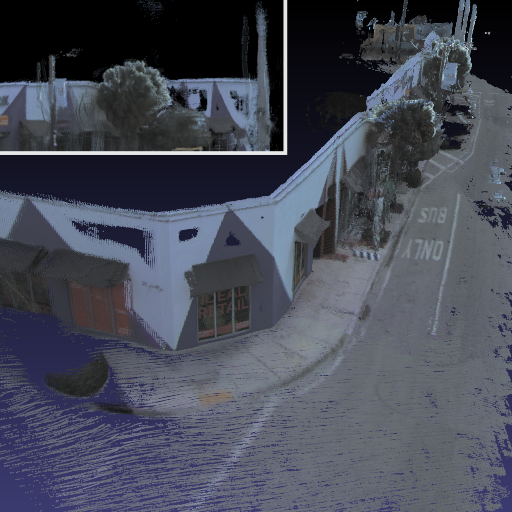} &
     \includegraphics[width=\gridwidthimg]{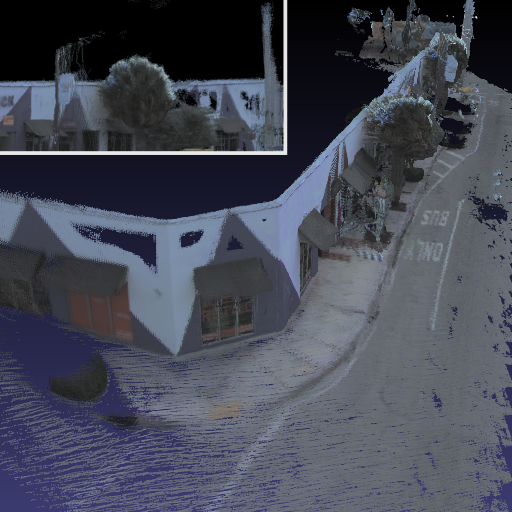} \\
     
     \includegraphics[width=\gridwidthimg]{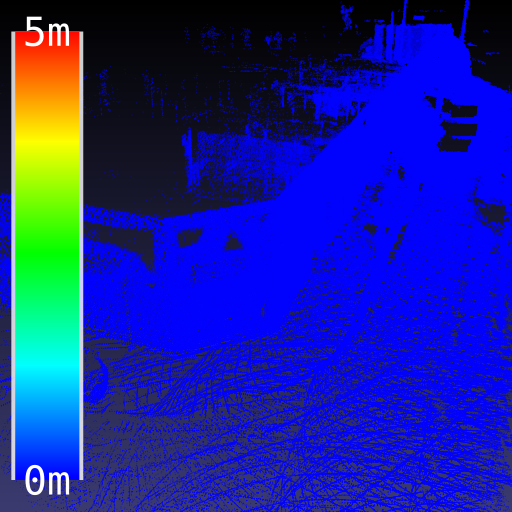} &
     \includegraphics[width=\gridwidthimg]{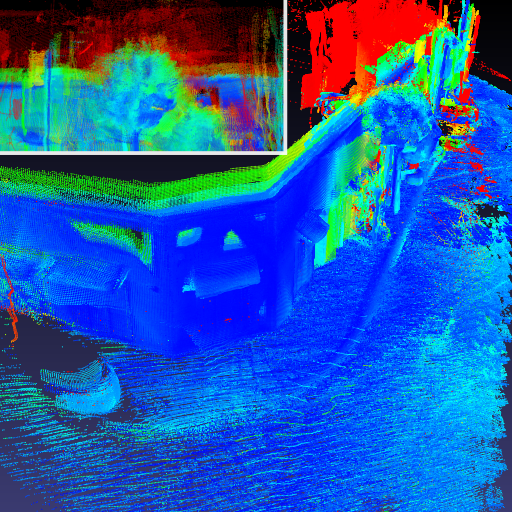} &
     \includegraphics[width=\gridwidthimg]{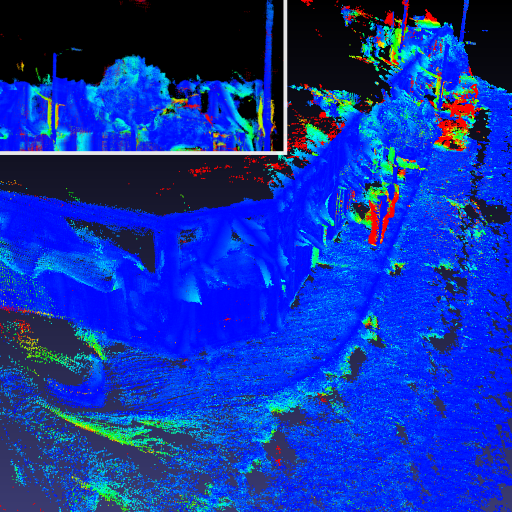} &
     \includegraphics[width=\gridwidthimg]{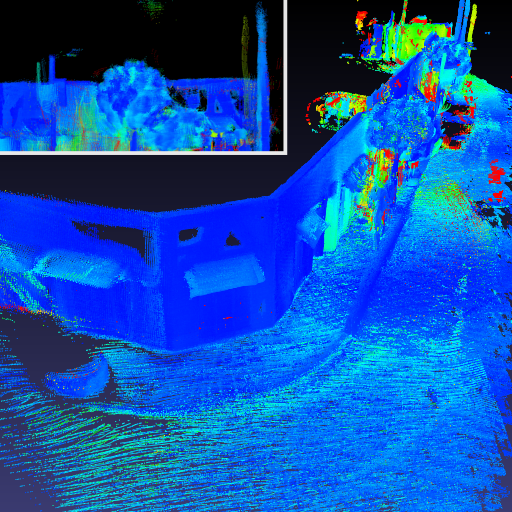} &
     \includegraphics[width=\gridwidthimg]{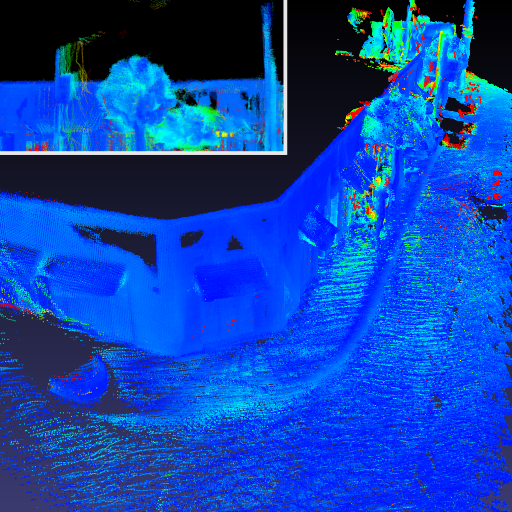} \\

  \end{tabular}
  
  \caption{\textbf{Abs. and Rel. Err. per percentile and Abs. Err. Heat Map:} The first and second rows show errors per percentiles averaged over the whole validation set. We visualize one scene by its RGB color and render the absolute error (without occlusion filtering) per point in the third and last row, respectively.}

  \label{fig:val-percentile}
\end{figure*}
\setlength{\tabcolsep}{4pt}

\newcommand{\better}{\color{green}{$\searrow$}}
\newcommand{\worser}{\color{red}{$\nearrow$}}

\begin{table*}[!t]

    \centering
    \caption{\textbf{Quantitative Errors of Change Objects in test set}}
    \resizebox{\textwidth}{!}{
        \begin{tabular}{l | l l l | l l l | l l l | l l l }
            
            \toprule
            
            \multicolumn{1}{l|}{} &
            \multicolumn{6}{c|}{VGGT\cite{vggt}} &
            \multicolumn{6}{c}{MapAny\cite{mapany}} \\
            
            \midrule
            
            \multicolumn{1}{l|}{} &
            \multicolumn{3}{c|}{Abs. Err.} &
            \multicolumn{3}{c|}{Rel. Err.} & 
            \multicolumn{3}{c|}{Abs. Err.} &
            \multicolumn{3}{c}{Rel. Err.} \\
            
            Method &
            $\text{P}_{50}\downarrow$ & $\text{P}_{85}\downarrow$ & $\text{P}_{95}\downarrow$ &
            $\text{P}_{50}\downarrow$ & $\text{P}_{85}\downarrow$ & $\text{P}_{95}\downarrow$ &
            $\text{P}_{50}\downarrow$ & $\text{P}_{85}\downarrow$ & $\text{P}_{95}\downarrow$ &
            $\text{P}_{50}\downarrow$ & $\text{P}_{85}\downarrow$ & $\text{P}_{95}\downarrow$ \\

            \midrule
            wo. refinement &
            
            0.359 & 0.780 & 1.521 &
            \textbf{0.050} & 0.241 & 0.530 &
            1.076 & 1.493 & 2.192 &
            0.087 & 0.190 & \textbf{0.274} \\

            \midrule
            \textbf{No CD Map} & & & & & & & & & & & & \\
            
            ~~+ icp &
    
            0.541~\worser & 0.955~\worser & 1.653~\worser &
            0.153~\worser & 0.325~\worser & 0.539~\worser &
            0.908~\better & 1.403~\better & 2.096~\better &
            0.186~\worser & 0.415~\worser & 0.589~\worser \\
                    
            ~~+ graph &

            0.496~\worser & 1.204~\worser & 2.082~\worser &
            0.065~\worser & 0.321~\worser & 0.609~\worser &
            1.124~\worser & 1.761~\worser & 2.657~\worser &
            0.097~\worser & 0.254~\worser & 0.441~\worser \\
            
            ~~+ flow match &

            0.656~\worser & 1.162~\worser & 1.911~\worser &
            0.073~\worser & 0.322~\worser & 0.685~\worser &
            1.109~\worser & 1.763~\worser & 2.571~\worser &
            0.120~\worser & 0.431~\worser & 0.953~\worser \\

            \midrule
            \textbf{\makecell[l]{CD Map by \\(ME-CPT, VGGT)}} &
            & & & & & &
            & & & & & \\
            
            ~~+ icp &
        
            0.368~\worser & 0.743~\better & 1.458~\better &
            0.086~\worser & 0.237~\better & 0.437~\better &
            0.691~\better & 1.109~\better & 1.812~\better &
            0.117~\worser & 0.282~\worser & 0.436~\worser \\
            
            ~~+ graph &

            0.381~\worser & 0.895~\worser & 1.670~\worser &
            0.061~\worser & 0.253~\worser & 0.550~\worser &
            0.817~\better & 1.273~\better & 2.114~\better &
            0.073~\better & 0.254~\worser & 0.556~\worser \\
            
            ~~+ flow match & 
            
            0.262~\better & 0.563~\better & 1.231~\better &
            0.057~\worser & 0.148~\better & 0.313~\better &
            0.544~\better & 0.924~\better & 1.567~\better &
            0.093~\worser & 0.209~\worser & 0.313~\worser \\
            
            \midrule
            \textbf{\makecell[l]{CD Map by \\(ME-CPT, MapAny)}} &
            & & & & & &
            & & & & & \\
            
            ~~+ icp &

            0.375~\worser & 0.720~\better & 1.437~\better &
            0.092~\worser & 0.245~\worser & 0.442~\better &
            0.705~\better & 1.147~\better & 1.830~\better &
            0.131~\worser & 0.296~\worser & 0.436~\worser \\
            
            ~~+ graph &

            0.343~\better & 0.839~\worser & 1.630~\worser &
            0.065~\worser & 0.253~\worser & 0.574~\worser &
            0.900~\better & 1.401~\better & 2.254~\worser &
            0.086~\better & 0.314~\worser & 0.673~\worser \\
            
            ~~+ flow match & 

            0.272~\better & 0.558~\better & 1.218~\better &
            0.057~\worser & 0.163~\better & 0.347~\better &
            0.559~\better & 0.953~\better & 1.631~\better &
            0.092~\worser & 0.210~\worser & 0.342~\worser \\

            \midrule
            \textbf{GT CD Map} &
            & & & & & &
            & & & & & \\
            
            ~~+ icp &

            0.350~\better & 0.686~\better & 1.405~\better &
            0.078~\worser & 0.208~\better & 0.395~\better &
            0.660~\better & 1.067~\better & 1.758~\better &
            0.111~\worser & 0.243~\worser & 0.339~\worser \\
            
            ~~+ graph &

            0.308~\better & 0.660~\better & 1.410~\better &
            0.056~\worser & 0.185~\better & 0.379~\better &
            0.809~\better & 1.164~\better & 1.936~\better &
            \textbf{0.061}~\better & \textbf{0.185}~\better & 0.351~\worser \\
            
            ~~+ flow match &

            \textbf{0.250}~\better & \textbf{0.520}~\better & \textbf{1.186}~\better &
            0.056~\worser & \textbf{0.146}~\better & \textbf{0.310}~\better &
            \textbf{0.529}~\better & \textbf{0.886}~\better & \textbf{1.534}~\better &
            0.091~\worser & 0.205~\worser & 0.296~\worser \\
            
            \bottomrule
        \end{tabular}
    }
    
    \label{tab:cd_and_refine}
\end{table*}
\def\gridwidth{0.49\textwidth}
\def\gridwidthimg{0.14\textwidth}
\setlength{\tabcolsep}{1pt}

\begin{figure*}[t]
  \centering

  \begin{tabular}{c c c c c c c}

    RGB + CD & lidar & VGGT & refined by ICP & refined by graph & refined by flow & GT \\

    \includegraphics[trim={0 0 0 0cm},clip,width=\gridwidthimg]{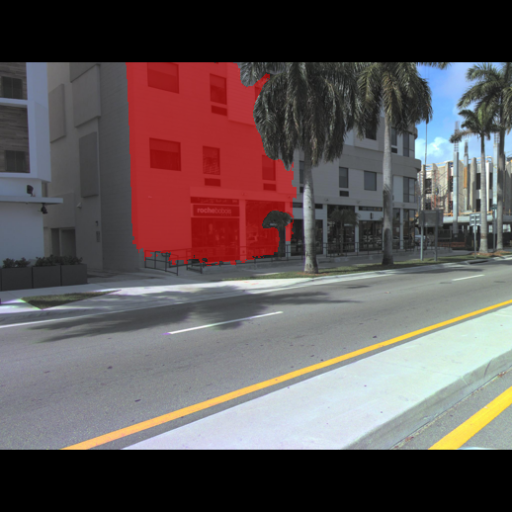} &
    \includegraphics[trim={0 0 0 0cm},clip,width=\gridwidthimg]{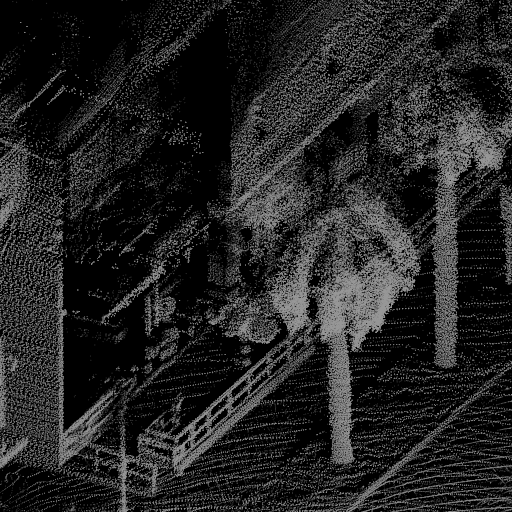} &
    \includegraphics[trim={0 0 0 0cm},clip,width=\gridwidthimg]{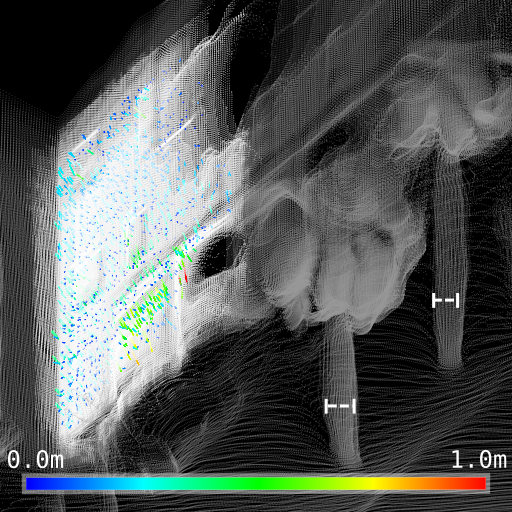} &
    \includegraphics[trim={0 0 0 0cm},clip,width=\gridwidthimg]{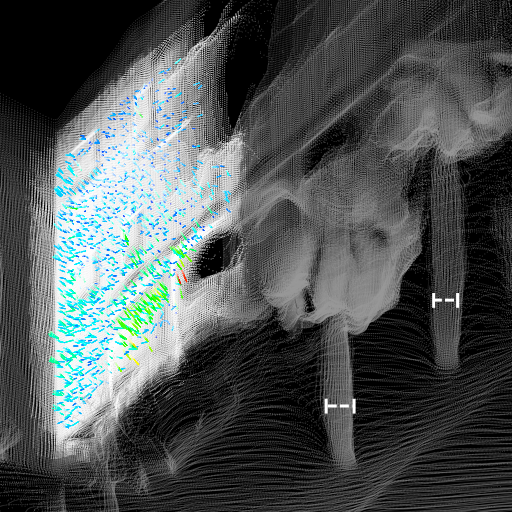} &
    \includegraphics[trim={0 0 0 0cm},clip,width=\gridwidthimg]{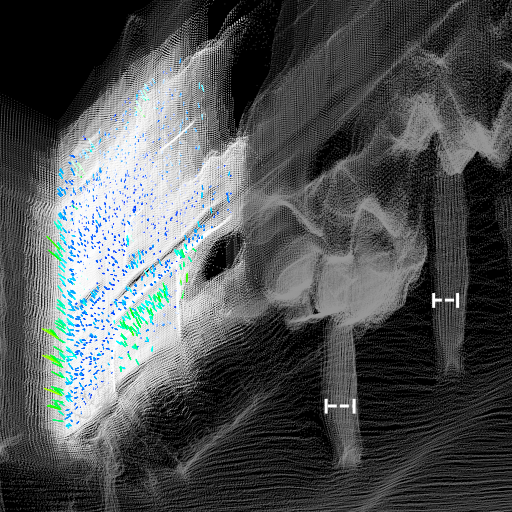} &
    \includegraphics[trim={0 0 0 0cm},clip,width=\gridwidthimg]{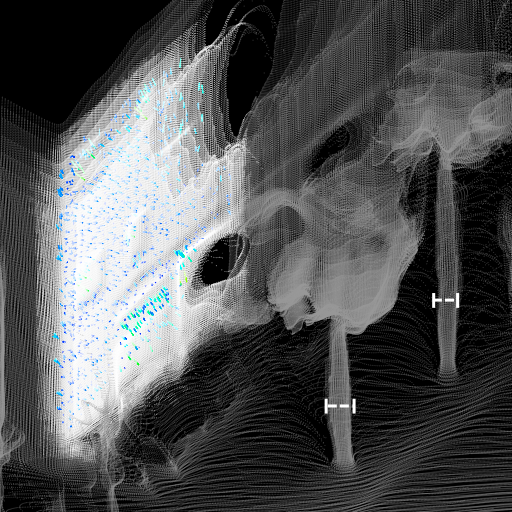} &
    \includegraphics[trim={0 0 0 0cm},clip,width=\gridwidthimg]{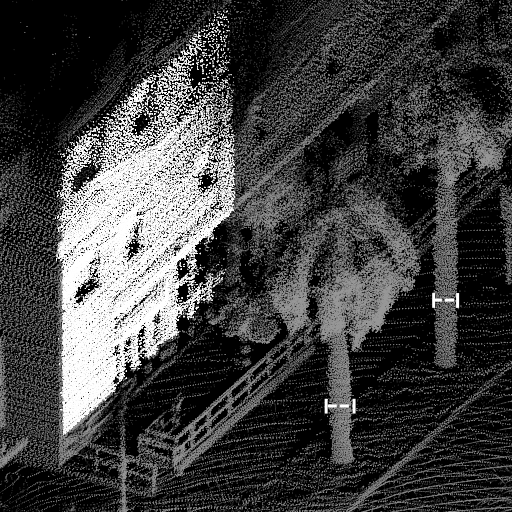} \\

    \includegraphics[trim={0 0 0 0cm},clip,width=\gridwidthimg]{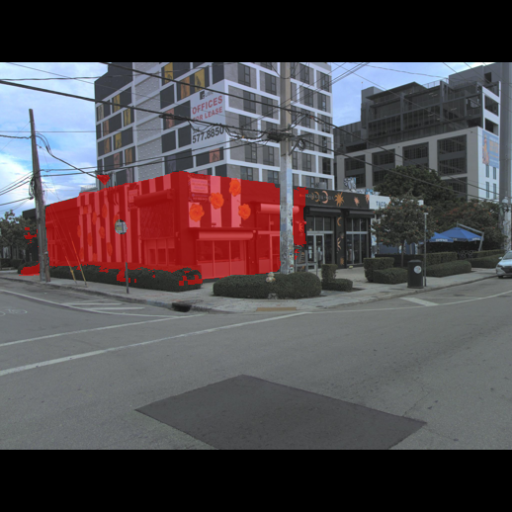} &
    \includegraphics[trim={0 0 0 0cm},clip,width=\gridwidthimg]{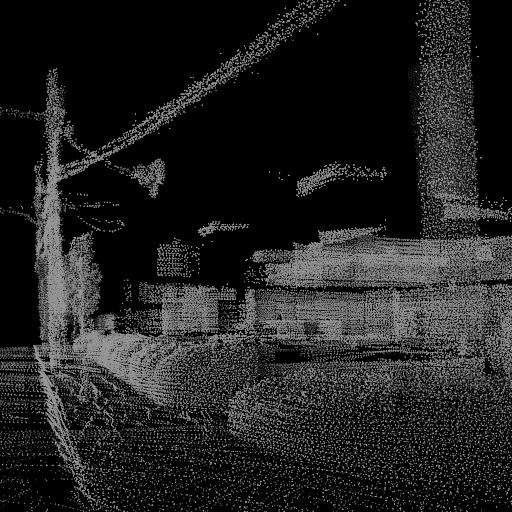} &
    \includegraphics[trim={0 0 0 0cm},clip,width=\gridwidthimg]{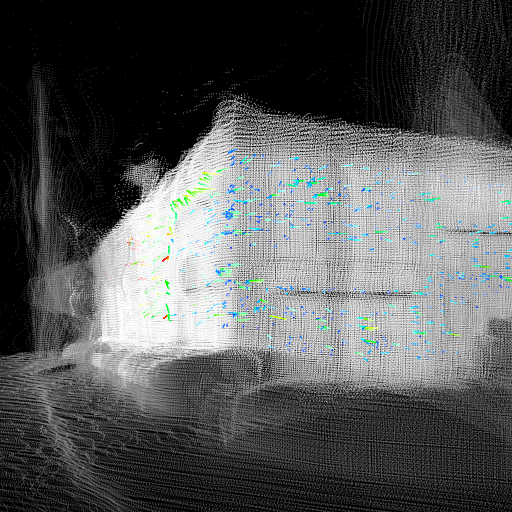} &
    \includegraphics[trim={0 0 0 0cm},clip,width=\gridwidthimg]{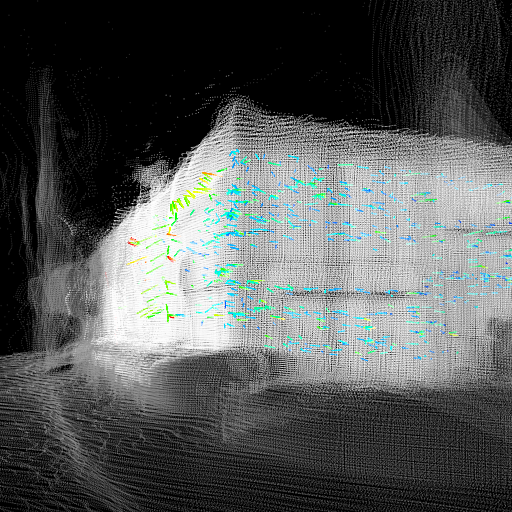} &
    \includegraphics[trim={0 0 0 0cm},clip,width=\gridwidthimg]{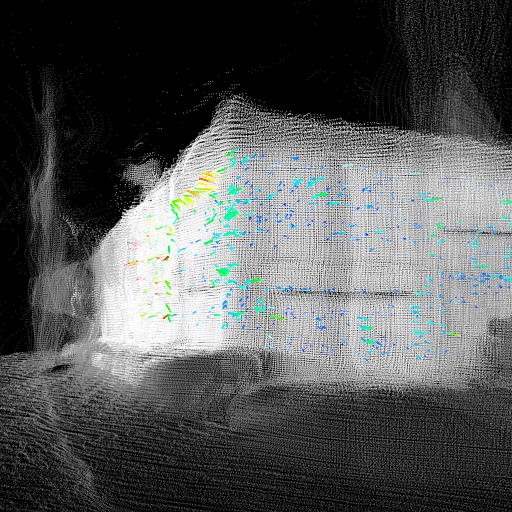} &
    \includegraphics[trim={0 0 0 0cm},clip,width=\gridwidthimg]{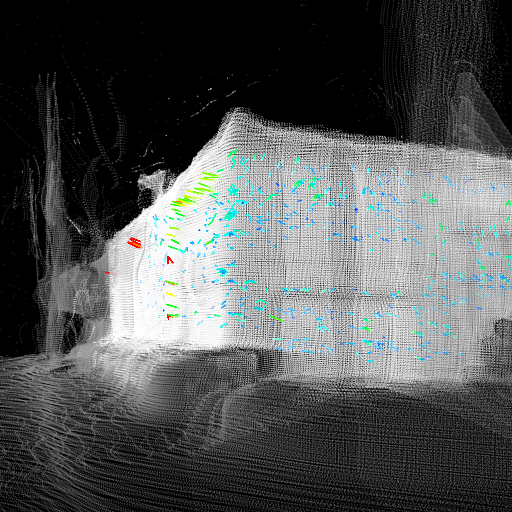} &
    \includegraphics[trim={0 0 0 0cm},clip,width=\gridwidthimg]{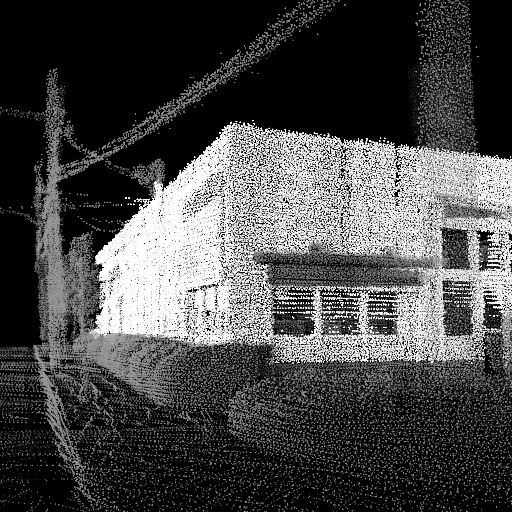} \\
    
  \end{tabular}
  
  \caption{\textbf{Qualitative Results across Refinement:} Change masks predicted by ME-CPT(VGGT) are shown in the first column and their corresponding VGGT points are the white points from 3rd to 6th columns, where the white points in the last column are ground truth change object points.}

  \label{fig:test-visual2}
\end{figure*}
\def\gridwidth{0.49\textwidth}
\def\gridwidthimg{0.24\textwidth}
\setlength{\tabcolsep}{2pt}

\begin{figure*}[t]
  \centering

  \begin{tabular}{c c c c}

    Outdated LiDAR & GT & RGB Img. & CD Map (ME-CPT, VGGT)\\

    \includegraphics[width=\gridwidthimg]{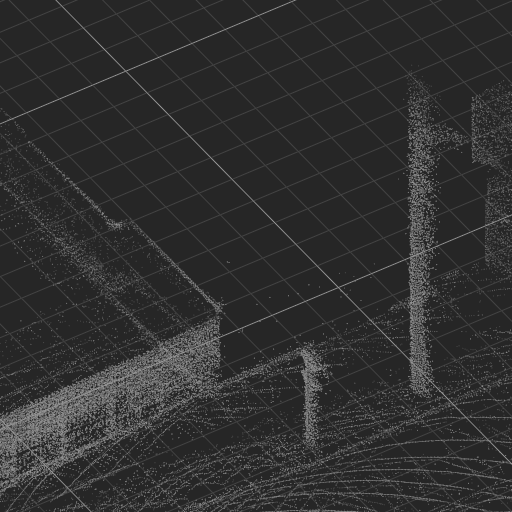} &
    \includegraphics[width=\gridwidthimg]{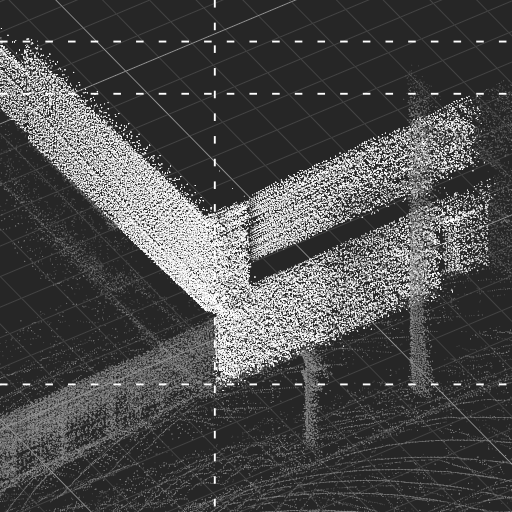} & 
    \includegraphics[width=\gridwidthimg]{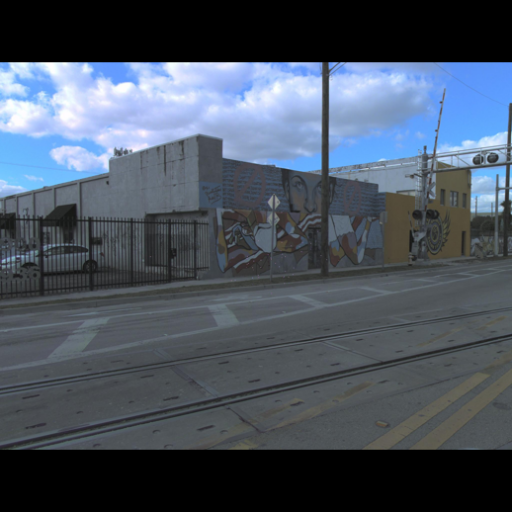} &
    \includegraphics[width=\gridwidthimg]{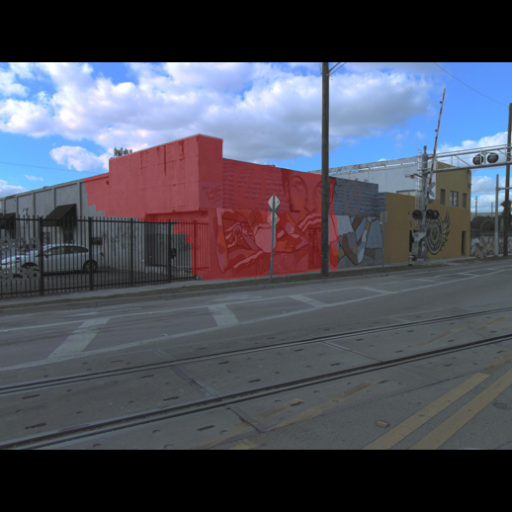} \\
    
    \midrule
    \textbf{Absolute Error} \\
    VGGT & VGGT (flow match) & MapAny & MapAny (flow match) \\
    
    \includegraphics[width=\gridwidthimg]{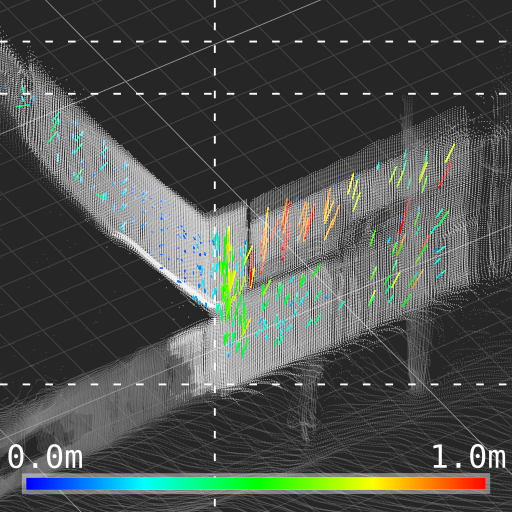} & 
    \includegraphics[width=\gridwidthimg]{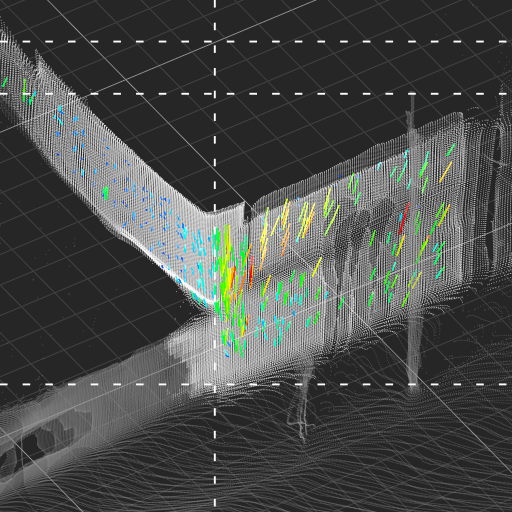} & 
    \includegraphics[width=\gridwidthimg]{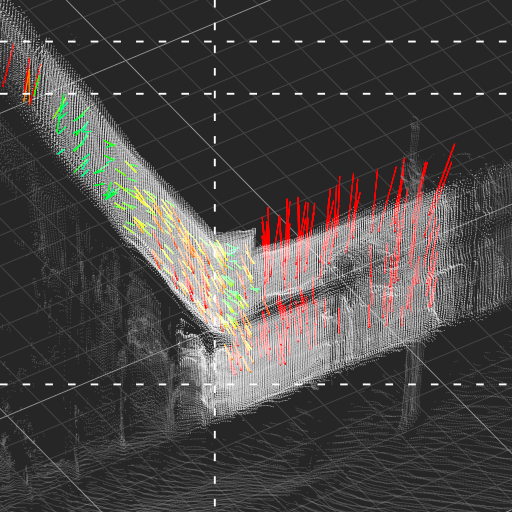} &
    \includegraphics[width=\gridwidthimg]{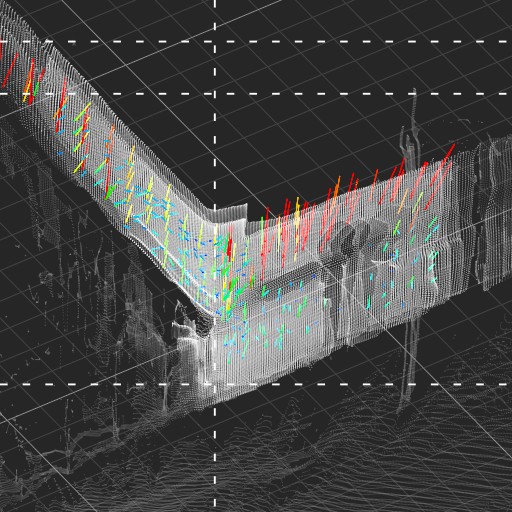} \\
    
    \midrule
    \textbf{Relative Error} \\
    VGGT & VGGT (flow match) & MapAny & MapAny (flow match) \\

    \includegraphics[width=\gridwidthimg]{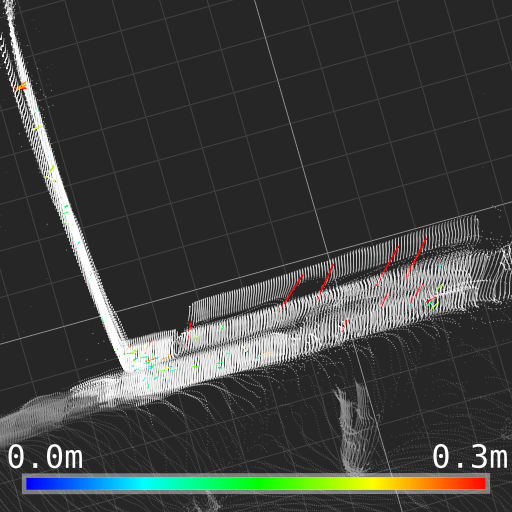} &
    \includegraphics[width=\gridwidthimg]{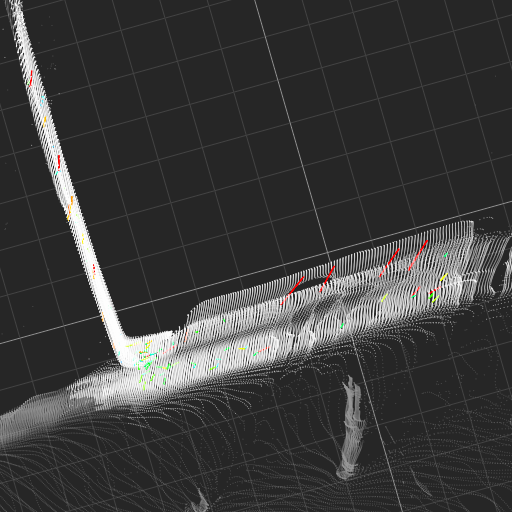} &
    \includegraphics[width=\gridwidthimg]{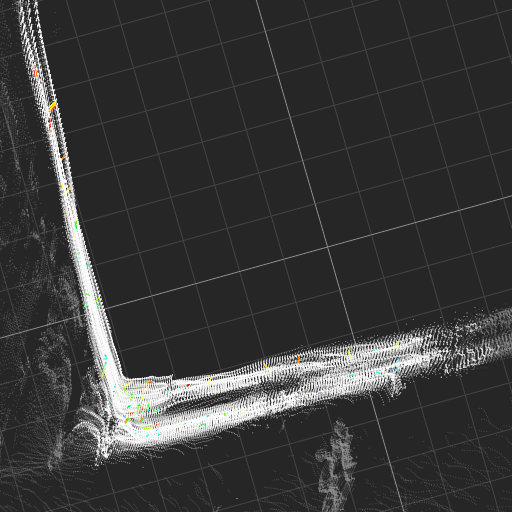} &
    \includegraphics[width=\gridwidthimg]{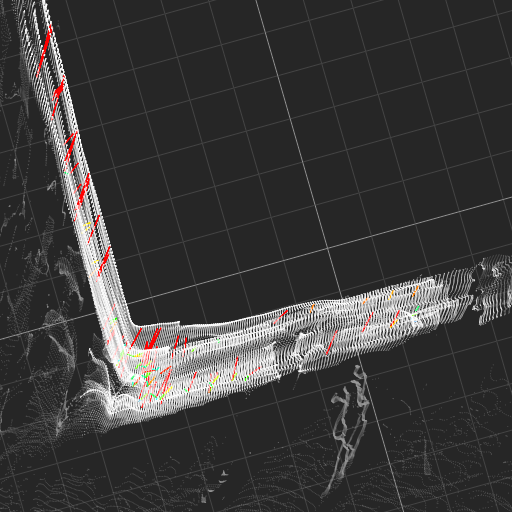} \\
    
  \end{tabular}
  
  \caption{\textbf{Qualitative Results across VGGT and MapAny:} We visualize the errors by lines and render them based on their distance. MapAny points after refinement have lower absolute distances but their wall points on the left side are split into layers after refinement.}

  \label{fig:test-visual}
\end{figure*}
\setlength{\tabcolsep}{3pt}

\begin{table}[]
    \centering
    \caption{\textbf{Online flow-matching ablation using ground-truth change masks.} $P_{\mathrm{out}}^{UC}$ denotes the unchanged subset of the outdated LiDAR map, while $\hat{P}{\mathrm{upd}}$ denotes the pseudo-updated target formed by inserting COLMAP points at changed pixels into $P{\mathrm{out}}$. ``Post.'' indicates whether grid-Laplacian smoothing is applied to the predicted point displacements. $P_{50}$, $P_{85}$, and $P_{95}$ are the corresponding percentiles of absolute map-frame error (Abs. Err.) and cross-frame relative-consistency error (Rel. Err.); lower is better. Bold indicates the best result in each column.}
    \resizebox{0.5\textwidth}{!}{
        \begin{tabular}{l | c | c | c | c | c | c | c }

            \toprule
            
            \multicolumn{2}{c}{} &
            \multicolumn{3}{c|}{Abs Err.} & \multicolumn{3}{c}{Rel Err.} \\
        
            \midrule
            
            target & Post. &
            $\text{P}_{50}\downarrow$ & $\text{P}_{85}\downarrow$ & $\text{P}_{95}\downarrow$ &
            $\text{P}_{50}\downarrow$ & $\text{P}_{85}\downarrow$ & $\text{P}_{95}\downarrow$ \\
            
            \midrule
            $P_{\text{out}}^{UC}$ & &
            0.338 & 0.642 & 1.299 & 0.063 & 0.199 & 0.426 \\
            
            $P_{\text{out}}^{UC}$ & V &
            0.357 & 0.657 & 1.317 & 0.059 & 0.193 & 0.415 \\
        
            $\hat{P}_{\text{upd}}$ & &
            \textbf{0.247} & 0.524 & 1.189 & 0.058 & 0.156 & 0.323 \\

            $\hat{P}_{\text{upd}}$ & V &
            0.250 & \textbf{0.520} & \textbf{1.186} & \textbf{0.056} & \textbf{0.146} & \textbf{0.310} \\

            \bottomrule
        \end{tabular}
    }
    
    \label{tab:table-arch-choice}
\end{table}

\section{Experiments and Results}
\label{sec: exp}

\subsection{Datasets}
\label{subsec: data}

We annotate a new set of outdated scenes, SceneEditedV2, focusing on visible building surfaces. The train, validation and test splits contain 64/10/30 scenes, which contain 3969/680/1786 images, respectively. 

\subsection{Evaluation}
\label{subsec: eval}

\paragraph{Fixed Correspondences}
The Chamfer Distance (CD), Modified Hausdorff Distance (MHD), and Median Point Distance (MPD) associate points by nearest neighbor, so the correspondence is chosen by the prediction being evaluated. Noisy geometry can therefore match whichever target point is closer, and the resulting scores conceal how much of an object is aligned and how much is displaced. Instead, we fix correspondences by pixel identity, projecting the target LiDAR map into frame $t$ with known camera parameters. We retain the LiDAR point of smallest depth, discarding the rest as occluded, giving the visible set $\mathcal{P}_{t, full}$. Every pixel holding both a retained LiDAR point and an image-derived point forms a pair regardless of whether they are the closest point pair.

\paragraph{Occlusion Filtering}
Because LiDAR returns on foreground objects are sparse, background points project through the gaps between them and pair with foreground image points. We remove these wrong associations by exploiting the resolution dependence of the projection. We repeat the projection process but on a 10\% resolution image plane, yielding $\mathcal{P}_{t, low}$: the foreground object occludes a wider neighborhood, and the background object points that survived through the gaps are suppressed. Thus, we further filter $\mathcal{P}_{t, full}$ by $\mathcal{P}_{t}=\mathcal{P}_{t, full} \cap \mathcal{P}_{t, low}$. 

\paragraph{Metrics}
\textit{Absolute Error (Abs. Err.)} is the L2 distance between the LiDAR and image-derived points at each pixel in $\mathcal{P}_{t}$, reported as a percentile distribution so that aligned and misaligned portions remain distinguishable. \textit{Relative Error (Rel. Err.)} measures the cross-frame consistency of image-derived geometry regardless of global pose. For pixels $i\in\mathcal{P}_s$ and $j\in\mathcal{P}_t$ in different frames, we only accept the pair when their LiDAR points satisfy $\|x_i^{lid} - x_j^{lid}\| < d_{max}$ with $d_{max}=0.2$\,m, so that both pixels observe the same physical surface. Pixels with no partner within $d_{max}$ are discarded. We then report \cref{eq:rel}. Association here is computed on LiDAR alone, so unlike CD or MHD it cannot be influenced by the geometry under evaluation.

\begin{align}
\text{Abs. Err.} &= \big\{\, \|x_i^{img} - x_i^{lid}\|_2 \;:\; i \in \mathcal{P}_t \,\big\}
\label{eq:abs} \\[1pt]
\text{Rel. Err.} &= \Big\{\, \big|\, \|x_i^{img} - x_j^{img}\|_2 - \|x_i^{lid} - x_j^{lid}\|_2 \,\big| \;:\; \nonumber \\
&\qquad i \in \mathcal{P}_s,\; j \in \mathcal{P}_t,\; s \neq t,\;
\|x_i^{lid} - x_j^{lid}\|_2 < d_{max} \,\Big\}
\label{eq:rel}
\end{align}

\subsection{Is current image-derived geometry accurate enough for map updating?}
\label{subsec: scenerecon}

To answer this question, we evaluate four sources of image-derived geometry: DepAny~\cite{depanyv3}, COLMAP~\cite{colmap1, colmap2}, VGGT~\cite{vggt}, and MapAny~\cite{mapany}. All operate at a common resolution ($392\times518$), and are scored on the same $\mathcal{P}_{t}$ restricted to pixels where every method produces a valid point. Also, we employ DepAny~\cite{depanyv3} and YOLO\cite{jocher2026ultralytics} to further mask out pixels belonging to sky, pedestrian, and vehicles.

Comparing \cref{tab:img_rec_qual} and \cref{fig:val-percentile}, we first identify a limitation of the CD, MHD, and MPD metrics: they miss the shattered surface reconstruction seen in COLMAP. Also, any single average-based number will be misleading if two curves intersect, and most of the curves in \cref{fig:val-percentile} do.

This also answers whether current image-derived geometry is accurate enough for map updating: no. COLMAP-based point clouds have shattered surfaces even though it reaches the lowest errors. VGGT has the smallest fraction of large absolute errors but larger relative errors. MapAny has the smallest fraction of large relative errors but its absolute errors are consistently higher than VGGT.

\subsection{Does detecting the change before refinement matter?}

\paragraph{3D Change Detection Model}
We adopt ME-CPT~\cite{zhang2025mecpt} as the 3D change detection model, which employs PointTransformerV3~\cite{wu2024point} to predict per-voxel change labels between two point clouds. We retrain ME-CPT on the SceneEditedV2 training set in the cross-modal setting required by our task, pairing the LiDAR reference map against image-derived geometry: one model for LiDAR–VGGT and one for LiDAR–MapAny. We select each model's best checkpoint on the validation set. During inference of the test set, we voxelize the image-derived points, pass them to the corresponding model, and propagate the predicted voxel labels back to the image-derived points (pixels), which yields 2D change maps for the subsequent map update. 

\paragraph{Change Object Focused Metric}
As in \cref{subsec: scenerecon}, we score on pixels valid across VGGT and MapAny, but we further restrict the point pairs for evaluation to change objects only using ground truth change labels. The ground truth change labels ensure that the number of evaluation point pairs is identical and unaffected by false positives or false negatives, so the predicted change map is the only factor affecting refinement quality in \cref{eq:form}.

\paragraph{Joint Change Detection and Refinement}
We refine the SceneEditedV2 test scenes and compare both \texttt{Refine then Detect} (No CD Map block) and \texttt{Detect then Refine} in \cref{tab:cd_and_refine}. The results show that \texttt{Refine then Detect} genuinely makes the geometry worse. In contrast, \texttt{Detect then Refine} improves both absolute and relative error on VGGT point clouds refined by ICP and flow matching and improves absolute error on MapAny point clouds for all refinement methods.

\subsection{Which refinement method is best, and why?}

From \cref{tab:cd_and_refine}, we observe that flow matching has the lowest $\text{P}_{95}$ errors compared to  the other two refinement methods across VGGT, MapAny and predicted change maps. We visualize refinement results in \cref{fig:test-visual2}. Comparing the errors between VGGT and MapAny, VGGT has consistently lower absolute errors at all three measured percentiles, and lower relative shape error at $\text{P}_{50}$ and $\text{P}_{85}$ but not at $\text{P}_{95}$. We also visualize and compare VGGT and MapAny in \cref{fig:test-visual} using the change maps predicted from the LiDAR-VGGT model. 

In general, VGGT point clouds refined by flow matching are the best combination. They not only have the lowest absolute errors but also acceptable relative shape precision.

\subsection{Ablation Study for Online Flow Matching}

In the \texttt{Detect then Refine} pipeline, we insert COLMAP points at changed pixels into outdated LiDAR point clouds $P_{\text{out}}$, yielding a pseudo updated LiDAR $\hat{P}_{\text{upd}}$. Here we distinguish it by training the velocity field between unchanged image-derived point clouds and unchanged LiDAR point clouds $P_{\text{out}}^{UC}$, then mapping $P_{\text{curr}}^{\mathcal{I}}$ to $\hat{P}_{\text{curr}}^{\mathcal{I}}$. The results are listed in \cref{tab:table-arch-choice} and show that the pseudo updated LiDAR $\hat{P}_{\text{upd}}$ reduces the absolute error substantially.
\section{Conclusion}
\label{sec: conc}

We introduced a building surface focused extension SceneEditedV2, demonstrated the limitation of existing evaluation metrics and introduced the absolute map-frame accuracy and relative shape precision across LiDAR point clouds and image-derived geometry modalities. We also discussed the ordering question caused by the asymmetry between outdated maps and current image scenes, and pivoted the map update problem into a \texttt{Detect then Refine} pipeline. We further analyzed and demonstrated the performance of three different refinement processes across different predicted change maps, showing promising improvements from flow matching. Future work will focus on conditional flow matching, incorporating semantic features in the flow matching process.

{\small
\bibliographystyle{IEEEtran}
\bibliography{egbib}
}

\end{document}